\documentclass[11pt,letterpaper]{article}
\usepackage[margin=0.98in,headheight=14pt,headsep=13pt,footskip=25pt]{geometry}
\usepackage[T1]{fontenc}
\usepackage{lmodern,amsmath,amssymb,booktabs,graphicx,xcolor,microtype,fancyhdr}
\usepackage{titlesec}
\definecolor{ink}{HTML}{183449}
\definecolor{teal}{HTML}{006A71}
\usepackage[colorlinks=true,urlcolor=teal,linkcolor=teal,citecolor=teal]{hyperref}
\newcommand{\papertitle}{Transformers are wave transformers: A Hypothesis and Experimental Evidence}
\newcommand{\byline}{Zhenyu Feng}
\newcommand{\affiliation}{Saarland University}
\hypersetup{pdftitle={\papertitle},pdfauthor={\byline}}
\titleformat{\section}{\large\bfseries\sffamily\color{ink}}{\thesection}{.65em}{}
\titlespacing*{\section}{0pt}{11pt}{5pt}
\newcommand{\norm}[1]{\lVert #1\rVert}
\newcommand{\ip}[2]{\langle #1,#2\rangle}
\newcommand{\arx}[1]{\href{https://arxiv.org/abs/#1}{arXiv:#1}}
\newcommand{\figcap}[2]{\par{\small\textbf{Figure #1.} #2\par}}
\newcommand{\tabcap}[2]{\par{\small\textbf{Table #1.} #2\par}}
\newcommand{\lead}[1]{\textbf{\color{ink}#1}}
\begin{document}
\thispagestyle{plain}
\begin{center}
{\sffamily\bfseries\color{ink}\fontsize{21}{24}\selectfont
Transformers are wave transformers:\par}
\vspace{3pt}
{\sffamily\bfseries\color{teal}\fontsize{16}{19}\selectfont
A Hypothesis and Experimental Evidence\par}
\vspace{6pt}
{\sffamily\byline\par}{\small\affiliation\par}
\end{center}
\begin{quotation}\small\noindent
\textbf{Abstract.}
We hypothesize that Transformers act as wave transformers by modulating, mixing, and selectively transmitting oscillations across token positions. We test three predictions in Qwen3-0.6B-Base without low-bit quantization. First, token roles should predict the amplitude and phase of a task-relevant component of attention scores. On irregularly spaced lookup tables, a sinusoid with 32 frozen coefficients indexed by token roles recovers 98.2\% of the mean pairing-margin loss caused by removing the score contribution of one rotary coordinate pair. A template indexed by position modulo four recovers 41.7\%. Second, phase and mixing rules should predict changes in internal activations. A phase rule calibrated on one-token delimiter shifts predicts the effects of larger shifts. Across four periodically formatted input sources, it reduces squared error at a layer-2 feed-forward block by 68.34\% to 86.92\% relative to predicting no change. Two-tone perturbations yield the predicted sum and difference components under two of three tested conditions. Third, frequency-dependent responses should influence model outputs. A layer-9 attention head retains a low-frequency preference when its attention weights are frozen. Subtracting the isolated value contribution changes final logits more at low frequencies. Matching intervention magnitudes reduces the between-head preference ratio from 1.713 to 1.007. These findings support the hypothesis for specific computations in one model. Cross-model replication is underway. Whether distinct facts occupy independently readable frequency bands remains open.
\end{quotation}
\section{The wave-processing hypothesis}
What would it mean for a Transformer to transform waves? We use the term \emph{wave transformer} to describe a proposed mechanism in an existing model. Any sequence admits a Fourier expansion. We test whether rules for modulation, mixing and transmission predict how an intervention changes internal states and outputs.

Consider a lookup table. On regular rows, a token's role and its position modulo four coincide. Randomizing the row spacing separates the two. If token roles modulate a task-relevant oscillation, a template indexed by role should recover more of the retrieval margin than one indexed by position.
\begin{center}
\includegraphics[width=.94\linewidth]{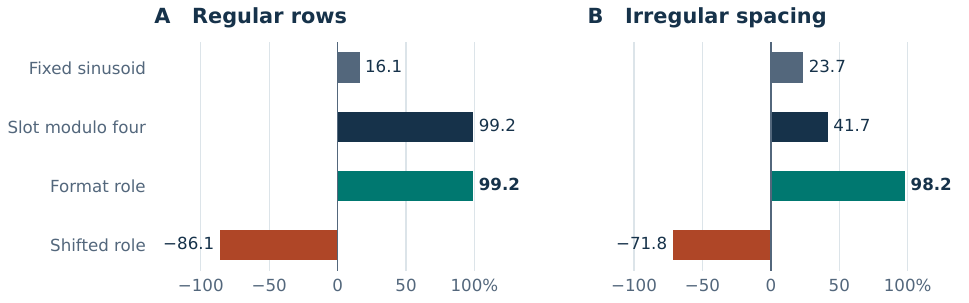}
\end{center}
\vspace{-5pt}
\figcap{1}{Recovery of the mean pairing-margin loss after removing one rotary score contribution. Regular rows confound role and slot. Introducing irregular spacing separates them by 56.5 percentage points. A negative value indicates a larger loss than removal alone.}
\smallskip

\lead{Scope.} Prior work documents oscillations and spectral structure \cite{hong,ruscio,maitra}. We test predictions at separate sites in one pretrained decoder.
\newpage

\section{A wave model of Transformer computation}
A wave here is an oscillating component across token positions. Network depth indexes successive transformations, without an assumption of physical time or a conserved wave equation. We propose three operational tests. \emph{Modulation} should let a small set of structural variables predict a task-relevant phase and amplitude. \emph{Transformation} should predict how frequencies move or combine. \emph{Readout} should link a frequency-dependent internal response to an output intervention.

For activation vectors $x_{\ell,t}$ at layer $\ell$, write the discrete Fourier transform on a window of $N$ positions as
\begin{equation}
 \widehat x_{\ell,k}=\frac1N\sum_{t=0}^{N-1}x_{\ell,t}e^{-2\pi i kt/N},\qquad
 x_{\ell,t}=\sum_{k=0}^{N-1}\widehat x_{\ell,k}e^{2\pi i kt/N}.
 \label{eq:dft}
\end{equation}
This identity holds for any finite sequence. The empirical content comes from predicting effects of held-out interventions with parameters fixed in advance. A frequency $k$ denotes $k/N$ cycles per token. A rotary coordinate pair instead has an angular speed in radians per token \cite{rope}. We keep these two notions separate.

\lead{Attention transports and transforms modes.}
For a realized attention matrix $P$ and value matrix $V$, write $F$ for the transform in Eq.~\eqref{eq:dft}. On a complete sequence,
\begin{equation}
 F(PV)=(FPF^{-1})(FV).
 \label{eq:transport}
\end{equation}
A diagonal $FPF^{-1}$ would act separately on each frequency. A causal, content-dependent $P$ generally couples frequencies. A particular output can therefore respond at a frequency absent from an input \emph{difference} even with a fixed linear map. When the input changes, the attention matrix may change too. For a finite edit, the exact difference in one head is
\begin{equation}
 \Delta(PV)=P\,\Delta V+(\Delta P)V+(\Delta P)\Delta V.
 \label{eq:path}
\end{equation}
Freezing attention weights isolates the first term at that head. The value vectors can already contain the effects of earlier nonlinear operations.

\lead{Residual updates carry phase.}
For one Fourier component $z$ and the aggregate update $u$ on a residual path, the power change is
\begin{equation}
 \norm{z+u}^2-\norm z^2=2\,\mathrm{Re}\ip{z}{u}+\norm u^2 .
 \label{eq:power}
\end{equation}
The signed cross term permits reinforcement or cancellation. The same calculation holds for differences between two layouts. Nonlinear multiplication supplies an additional source of spectral coupling, analyzed in Section~\ref{sec:mix}.

\lead{Study design.} The experiments use a pretrained Qwen3-0.6B-Base checkpoint \cite{qwen,model}, with FP32 computation and no low-bit quantization. We retain the indices of the experimental records, which label layers 0 through 27. Synthetic retrieval, text, code and mathematics provide four input sources. Periodically reformatted examples are identified separately. We analyze each experiment separately using aggregate results. We do not pool observations across rounds.
\newpage

\section{Token roles modulate a task-relevant wave}
\label{sec:role}
For a two-dimensional query $(x,y)$ at position $i$ and key $(u,v)$ at $j$, let $d=i-j$. With counterclockwise rotary embeddings \cite{rope}, their contribution to a scaled dot product is
\begin{equation}
 S_{ij}=\gamma\big[(xu+yv)\cos(\omega d)+(xv-yu)\sin(\omega d)\big].
 \label{eq:rope}
\end{equation}
Here $\gamma$ is the attention scale. The first rotary pair uses $\omega=1$ radian per token. Rotation fixes the sinusoidal basis. The question is whether the coefficients can be predicted from structure alone. The phase experiment targeted the first rotary pair in layer 2, head 12. On eight examples from each of four sources, scores and post-softmax attention followed the imposed phase in 32 of 32 cases. The reported medians of the maximum phase errors were $0.29^\circ$ and $4.30^\circ$, respectively.

\lead{Replacing one score contribution.}
A table has four externally assigned roles: key, connector, value and row boundary. A template fitted on calibration tables and then frozen replaces the selected contribution, leaving the rest of the model active:
\begin{equation}
 \widetilde S_{ij}=a_{r_i r_j}\cos(i-j)+b_{r_i r_j}\sin(i-j).
 \label{eq:role}
\end{equation}
The template shares coefficients across token identities and uses $4^2\times2=32$ real numbers. For mean pairing margin $\bar m$, where $m$ rewards the correct pairing relative to a competing pairing, Figure~1 reports
\[
 100\,\frac{\bar m_{\rm replacement}-\bar m_{\rm removed}}
 {\bar m_{\rm intact}-\bar m_{\rm removed}}\ \%.
\]
On regular tables the role template recovers 99.2\%, and a full position-mean matrix recovers 98.3\%. With total length fixed and row spacing randomized, 62.9\% of positions on average depart from the regular four-slot pattern. Roles outperform slots on 28 of 32 new tables. The mean recovery difference of 56.5 points corresponds to roughly 0.180 logit using the reported denominator of about 0.318. Recovery measures an average local ablation effect. It does not imply matching individual predictions or replacing an entire head.

\lead{Does this wave carry the answer?}
In a separate donor test, exchanging values between keys changed the desired answer. Transplanting the corresponding periodic component reduced the original margin by 0.000023 logit on average, versus $-0.000003$ for unrelated donors. Deleting the pair or reversing its phase reduced the margin by 0.250511 or 0.202559. The answer-transfer test failed. The role labels are supplied externally. These tests do not establish that the model has learned the same categories.

\lead{A testable restriction on the coefficients.}
If the complex query and key depend only on their own roles, the matrix $C_{rs}=a_{rs}+i b_{rs}$ factors as $\gamma\overline q_r k_s$. Its complex rank is at most one. A rank-one fit would require at most 14 real degrees of freedom after accounting for complex rescaling. A held-out comparison with the unrestricted template could test whether role interactions require additional parameters. This rank constraint remains untested.
\newpage

\section{Input structure sets frequencies and phase}
\label{sec:layout}
\lead{Changing the grammar.}
On 32 new tables expressed in eight formats, the frozen role template fit the internal waveform better than a single sinusoid in every format. Only three formats met all reported output criteria. This distinction matters because a mean can conceal inconsistent responses across examples.
\begin{center}\small
\begin{tabular}{@{}lrrl@{}}
\toprule
Example syntax & Fit error & Recovery & Reported decision\\
\midrule
\texttt{Alice = cat} &10.4\%&96.4\%&Pass\\
\texttt{Alice : cat} &13.5\%&115.0\%&Miss\\
\texttt{Alice -> cat} &13.0\%&115.9\%&Pass\\
\texttt{Alice means cat.} &22.6\%&95.3\%&Miss\\
\texttt{Alice="cat"} &24.0\%&101.9\%&Miss\\
\texttt{Alice = "cat"} &33.3\%&75.6\%&Miss\\
\texttt{\{"Alice":"cat"\}} &25.8\%&---&Inconclusive\\
\texttt{Alice maps to cat.} &24.9\%&102.3\%&Pass\\
\bottomrule
\end{tabular}
\end{center}
\tabcap{1}{Cross-format transfer without refitting. Recovery above 100\% means that the replacement overshot the intact mean margin. Decisions include criteria beyond that mean.}

\lead{Changing the period.}
Within a 120-token window, rows of length $L=4,5,6,8,10$ predict fundamental bins $30,24,20,15,12$ and second harmonics $60,48,40,30,24$. All ten predicted peaks met the reported enhancement criteria on synthetic retrieval. Permuting values across keys retained 99.93--100.03\% of the second-harmonic amplitude. Shuffling content while preserving punctuation retained 92.12--98.72\%. Some peaks were already present in the input embeddings. They track arrangement more directly than answer identity.
\begin{center}
\includegraphics[width=.96\linewidth]{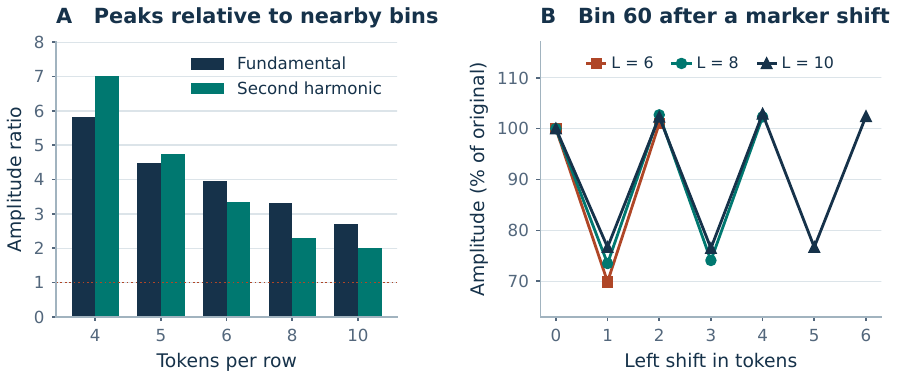}
\end{center}
\vspace{-5pt}
\figcap{2}{Synthetic layouts. A shows the reported branch fundamental and MLP second harmonic relative to nearby frequencies. B shows layer-2 MLP amplitude at the alternating bin after swapping the row marker with a filler. Line segments connect measured integer displacements.}

The broader study used 64 held-out materials and 1,664 input conditions. In periodically arranged text, code and mathematics, the MLP second harmonic met the criterion for three of five row lengths in each domain. This tests the same imposed layout on different content sources.
\newpage

\section{Phase predictions survive contextual processing}
Consider the exchange of a delimiter at $b_r$ with a filler $d$ places to its left in each row $r$. For disjoint swaps and $\omega_k=2\pi k/N$, the input change obeys
\begin{equation}
 \Delta\widehat x_k=\frac{e^{i\omega_k d}-1}{N}
 \sum_r e^{-i\omega_k b_r}(x_{b_r}-x_{b_r-d}).
 \label{eq:shift}
\end{equation}
At $k=60$ on a 120-point grid, even displacements make the prefactor vanish. Odd displacements reverse the sign of the moved contribution. Whether the total amplitude rises or falls depends on its alignment with all other terms. Figure~2B shows that the observed MLP amplitudes fell after odd shifts and approached baseline after even shifts.

\lead{Predicting an unseen displacement.}
If the summed marker--filler contrast is stable over displacements, a one-step calibration $C$ predicts the complex change at harmonic $h$ of an $L$-token row:
\begin{equation}
 \widehat{\Delta X_d}=C\,\frac{e^{2\pi i hd/L}-1}{e^{2\pi i h/L}-1},
 \qquad h\not\equiv0\pmod L.
\end{equation}
The experiment calibrated on 64 examples and evaluated on 64 others. At the layer-2 MLP the squared-error reductions relative to predicting no change were 86.92\%, 76.04\%, 68.34\% and 75.24\% for synthetic, text, code and mathematics, respectively. Their complex-vector direction cosines were 0.933, 0.873, 0.831 and 0.869. The rule therefore predicts more than the location of a peak.

\begin{center}\small
\begin{tabular}{@{}lrr@{}}
\toprule
Synthetic retrieval site & Squared-error reduction & Residual at predicted null\\
\midrule
Embedding &94.80\%&0.00\%\\
Layer 2 MLP &86.92\%&25.30\%\\
Layer 2 residual &90.82\%&14.41\%\\
Layer 9 residual &81.07\%&27.70\%\\
Layer 27 residual &30.07\%&98.72\%\\
\bottomrule
\end{tabular}
\end{center}
\tabcap{2}{Transfer of a one-step phase prediction to larger displacements. The last column reports the study's normalized residual on cancellation cases. The two columns have different denominators.}

\lead{Separating direct transmission from contextual change.}
At a frequency where the prefactor in Eq.~\eqref{eq:shift} vanishes, any shared tokenwise function of the embeddings also gives zero difference because it commutes with the swap. In a layer study with 64 discovery and 64 validation examples, six prespecified conditions each yielded a detectable layer-0 attention difference on all 64 validation examples. At bin 60 the reported magnitude was 0.00282, with a near-zero input difference. A direct residual copy cannot produce this. Position-dependent mixing in Eq.~\eqref{eq:transport} can. The null concerns the difference between layouts. Either sequence on its own can have nonzero power at that frequency.
\newpage
\section{Nonlinear mixing produces predictable components}
\label{sec:mix}
Write the gated feed-forward layer as $Y_t=W_{\rm down}(A_t\odot U_t)$ with $A_t=\mathrm{SiLU}(G_t)$ \cite{glu,qwen}. On the grid of Eq.~\eqref{eq:dft} the positionwise product obeys
\begin{equation}
 \widehat Y_k=W_{\rm down}\sum_{m=0}^{N-1}\widehat A_m\odot\widehat U_{(k-m)\bmod N}.
 \label{eq:mix}
\end{equation}
Real tones at $f_1$ and $f_2$ supply both positive and negative frequencies. This predicts terms at the sum and difference, with phase sums and differences. Replacing amplitudes $a,b$ by $2a,b$ or $2a,2b$ should multiply a bilinear interaction by two or four.

\lead{Controlled inputs.}
Two pairs, $(5,18)$ and $(8,27)$, predicted $(13,23)$ and $(19,35)$. At the layer-2 MLP the four targets met the reported criteria after changing the injection window or the second channel direction. The initial setting missed the criteria. For the first pair, doubling the two amplitudes together yielded ratios of 3.997 at the layer-2 MLP, 3.828 at the layer-27 residual and 3.863 at the logits. Four calibration phase settings predicted held-out logit interactions with median relative errors of 5.54\% and 4.51\% for the two pairs. The frequency refers to the edit along positions. Output changes are vectors over vocabulary entries.
\begin{center}
\includegraphics[width=.95\linewidth]{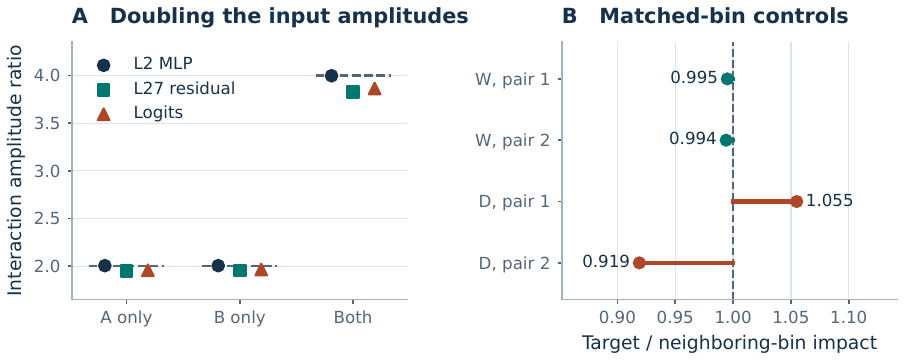}
\end{center}
\vspace{-5pt}
\figcap{3}{A shows the first pair against the dashed bilinear predictions. B compares the effects of target and equal-energy adjacent-bin edits. W changes the injection window and D changes direction. B plots point estimates only. The reported intervals all include one.}

\lead{Intervening on the products.}
On 24 new inputs, removing predicted components at layer 2 changed the final interaction by 4.15\% and 3.98\% in the window conditions, and by 11.29\% and 12.28\% in the direction conditions. Predicted reconstruction recovered 83.91\%, 84.78\%, 75.38\% and 80.54\% of these effects in the same order. Only the two direction conditions met both prespecified impact and recovery criteria. Correct phase outperformed reversed phase in each condition on all 24 examples. The nearby-bin controls in Figure~3B limit the inference to a causal contribution of the edited signal. They give little evidence for a downstream preference for those particular frequencies.
\newpage

\section{From endogenous mixing to selective transmission}
\lead{Normal inference without injected tones.}
A separate analysis ranked 1,458 frequency pairs on 64 discovery inputs and evaluated selected pairs on 64 held-out inputs. For a selected pair of real branch frequencies, Eq.~\eqref{eq:mix} gives a partial prediction at the target bins. The experiment compared prediction errors against a zero predictor. The strongest single pair depended on input source.
\begin{center}\small
\begin{tabular}{@{}lccrr@{}}
\toprule
Selection & Pair & Targets & Error reduction & Logit RMS after removal\\
\midrule
Real-source selection & 2, 4 & 2, 6 &1.69\% &0.007145\\
Synthetic selection & 2, 30 & 28, 32 &5.56\% &0.005967\\
Four-token layout & 30, 30 & 60 &10.72\% &0.043467\\
\bottomrule
\end{tabular}
\end{center}
\tabcap{3}{Natural branch products. Restoring the original terms gave logit RMS differences of 0.000008, 0.000007 and 0.000007. Replaying a known value checks reversibility.}

For the first pair, 43 of 48 real-source examples improved. Including the product of both entire mean-centered branches reduced target-bin error by 46.03\%. The difference frequency of $(2,4)$ overlaps an input bin, so the mere presence of that peak cannot identify its origin. At $N=120$, the conjugate self-products of bin 30 meet at bin 60. Their joint contribution is $2W_{\rm down}\mathrm{Re}(\widehat A_{30}\odot\widehat U_{30})$. The corresponding error reduction was 10.72\% on synthetic tables versus 0.91\%, 1.10\% and 1.01\% on text, code and mathematics. This ties one strong mixing contribution to a recurring input layout.

\lead{A local preference for the alternating component.}
A scan of 28 layers and 448 heads selected layer 8, head 1 for its relative response at bin 60. Its reported local gain statistic was 1.911, above one for 64 of 64 held-out items. A matched head scored 0.967. Replacing the whole candidate head affected logits more than replacing the control on only 21 of 64 items. The local statistic and the final-output comparison measure different properties.

In a new 64-item intervention, bin 60 accounted for 13.17\% of this head's layout-difference power. Removing only that bin changed logits by RMS 0.02448, compared with 0.09001 for the entire difference. Retaining only that bin yielded 0.08325 and adding it back after removal yielded 0.0000061. Only 26 of 64 removals brought the output closer to the original layout. The norm of a logit change gives no information about which answer it favors.

The equal-energy comparison against native neighboring bins favored bin 60 on 57 of 64 items, with ratio 1.212, below the stated 1.25 threshold. With channel direction held fixed the ratio fell to 1.077. Extrapolating from a prefix gave 1.055. These smaller ratios motivate separating frequency from direction.
\newpage

\section{Frequency and direction can be varied separately}
\label{sec:cross}
\lead{Crossing the two factors.}
A subsequent trial on 64 new inputs extracted directions from bins 60 and 58 of layer 8, head 1. It used the same edit energy across the following combinations. Both directions produced larger aggregate responses at bin 60 than at bin 58, including the direction taken from bin 58.
\begin{center}\small
\begin{tabular}{@{}lrrr@{}}
\toprule
Source of direction & $k=60$ & $k=58$ & $k=54$\\
\midrule
Bin 60 &0.01204&0.01099&0.01004\\
Bin 58 &0.01133&0.01045&0.01017\\
\bottomrule
\end{tabular}
\end{center}
\tabcap{4}{Final-logit change magnitudes for edits of equal energy. Rows identify the source of the channel direction. Columns give the frequency applied to it.}

\begin{center}
\includegraphics[width=.83\linewidth]{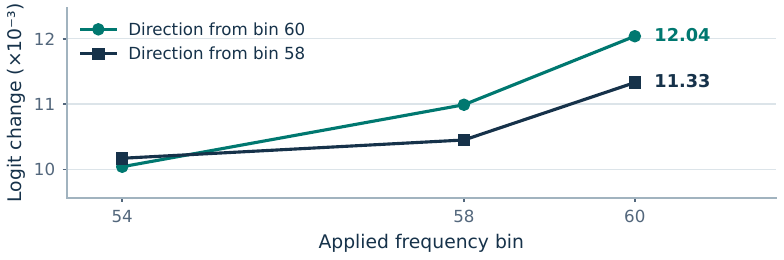}
\end{center}
\vspace{-4pt}
\figcap{4}{Descriptive comparison of the two channel directions. Lines connect the three tested frequencies. A preference for each original pairing would favor bin 58 in the second row. Both rows peak at 60 among the three bins.}

\lead{What the comparison measures.}
For a transparent summary let $m_{d,k}$ denote a displayed cell in Table~4. The ratio of column sums is
\[
 R_{\rm col}=\frac{m_{60,60}+m_{58,60}}{m_{60,58}+m_{58,58}}
 =\frac{0.02337}{0.02144}\simeq 1.090.
\]
Within the two rows, the ratios are 1.096 and 1.084, respectively. All three are descriptive ratios of rounded magnitudes. They do not estimate paired uncertainty. The original paired analysis did not meet its prespecified 1.10 threshold for a stable frequency or direction effect. Only seven of 64 examples favored the original frequency for both directions. The median absolute cosine between directions was 0.785, limiting how distinctly the experiment could probe them.

\lead{Why the next scan changed the question.}
At the Nyquist endpoint $k=60$ the real waveform is $(-1)^t$ and there is no independent sine quadrature. A layout with alternating punctuation can therefore produce an unusually strong peak. In an earlier, distinct eight-frequency perturbation experiment, a discovery split picked $k=1$ over $k=42$. Their output ratio reached 1.159 on held-out data, but the direction held in just 17 of 32 items against a requirement of 24. A universal low-frequency preference would be too strong a conclusion.

We next intervened at layer 8 and examined responses of 304 downstream heads. This question differs from identifying which bin is prominent in the layout-induced activation of the source head. These two observations alone cannot demonstrate conversion from an alternating pattern to a low-frequency response.
\newpage

\section{A frequency-selective value path reaches the output}
\label{sec:value}
The most direct evidence for selective transmission comes from three batches totaling 192 reported examples across four input sources. A sweep on a 120-point frequency grid used 60 editable positions and 61 frequency settings. The discovery protocol compared 304 heads at 30 nonzero full-cycle bins (including Nyquist), selecting layer 9, head 1 at $k=2$ and layer 9, head 15 as a control. The subsequent comparisons used held-out inputs.

\begin{center}\small
\begin{tabular}{@{}p{.44\linewidth}p{.38\linewidth}r@{}}
\toprule
Intervention or selection & Reported comparison & Ratio\\
\midrule
Frequency sweep & Low versus high response &1.189\\
Selected layer-9 head & Relative low-frequency preference &1.773\\
Freeze attention, change values & Relative preference of value path &1.878\\
Subtract isolated value component & Low versus other tested bins at logits &2.031\\
\bottomrule
\end{tabular}
\end{center}
\tabcap{5}{The sweep, local head, fixed-weight path and final-logit intervention have distinct comparison sets. Their ratios should not be multiplied or interpreted as cumulative gains.}

\lead{Locating the preference.}
A layer-8 perturbation alters the values entering layer 9. Holding attention weights fixed preserves $P\Delta V$ in Eq.~\eqref{eq:path}. The low-frequency preference survived this intervention. Selective subtraction of the value contribution affected final logits more at low frequency than at the other tested frequencies. This is causal evidence that a frequency-dependent internal component reaches the output under the intervention. Subtraction moved the result closer to the unperturbed output in only 31 of 64 cases. Other paths contribute and can interact destructively or constructively with it.

\begin{center}
\includegraphics[width=.94\linewidth]{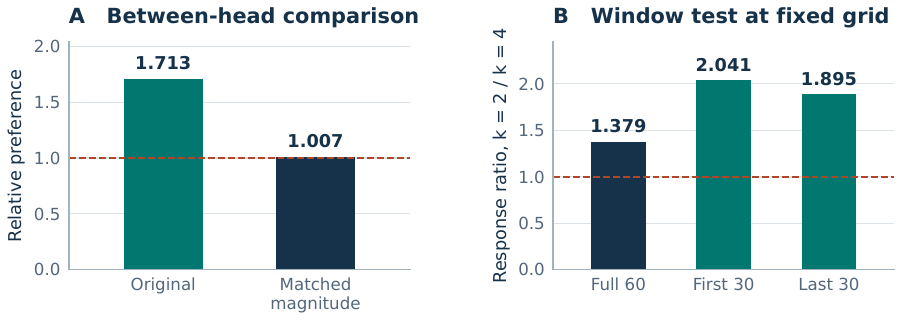}
\end{center}
\vspace{-5pt}
\figcap{5}{A compares two heads before and after matching the size of their interventions. B compares $k=2$ and $k=4$ on the same grid, with 60 or 30 edited tokens. The dashed line is equality.}

The between-head preference fell from 1.713 to 1.007 after magnitude matching. This is consistent with selectivity expressed in the strength of the local response. Matching can remove a genuine part of the causal effect. A point estimate near one does not establish exact equivalence or exclude additional downstream processing. Both short windows favored $k=2$ on all 64 reported examples, motivating the following control.
\newpage

\section{What can averaging explain?}
\label{sec:window}
We now analyze the reported window geometry independently. For a rectangular window of $n$ tokens starting at $b$, let $x_t=\cos(2\pi kt/120+\phi)$. The fraction of energy in its constant projection on the edited positions is $n\bar x^2/\sum_t x_t^2$. For the nondegenerate half- and whole-cycle cases used here, the cosine and sine both have energy $n/2$. Averaging this fraction over two phases separated by $\pi/2$ gives
\begin{equation}
 D_n(k)=\frac{1}{n^2}\left|\sum_{t=b}^{b+n-1}e^{2\pi i kt/120}\right|^2
       =\left[\frac{\sin(\pi kn/120)}{n\sin(\pi k/120)}\right]^2.
\end{equation}
The geometric sum removes dependence on $b$ after taking the magnitude. Over 60 positions $D_{60}(2)=D_{60}(4)=0$. Under this geometry a readout depending only on the arithmetic mean of the input edit cannot account for the full-window difference. On 30 positions, $D_{30}(4)=0$ but $D_{30}(2)=0.40566$. At this half-cycle setting the fraction for an individual phase ranges from zero to 0.81131. This is a fraction of input energy on the active window. It does not measure how much of the observed model effect the mean explains.

\lead{A prediction from the attention weights.}
Let $p_t$ be one frozen attention row and $I$ the edited positions. Suppose the incoming value changes are $v\cos(\omega t)$ or $v\sin(\omega t)$ on $I$ and zero elsewhere. The two output changes $y_c,y_s$ before projection satisfy
\[
 \sqrt{\norm{y_c}^2+\norm{y_s}^2}
   =\norm{v}\left|\sum_{t\in I}p_t e^{i\omega t}\right|.
\]
This follows by taking real and imaginary parts. A fixed averaging rule can give different gains at different frequencies. The upstream intervention in Section~\ref{sec:value} need not produce this value pattern.

\lead{A smooth readout without a dedicated frequency channel.}
For a scalar edit along a fixed direction, let a final readout average values with weights proportional to $\rho^j$, where $j$ counts steps back from the end of the window. Its gain over the two quadratures, up to a common normalization, is
\begin{equation}
 G_n(k;\rho)=\left|\frac{1-(\rho e^{2\pi i k/120})^n}{1-\rho e^{2\pi i k/120}}\right|.
\end{equation}
As a post hoc illustration, solve $G_{60}(2;\rho)/G_{60}(4;\rho)=1.379$. This gives $\rho=0.852915$ and a half-life of 4.36 tokens. Keeping this parameter fixed yields the following contrasts.
\begin{center}\small
\begin{tabular}{@{}lrrrr@{}}
\toprule
Window & $D_n(2)$ & $D_n(4)$ & Smooth readout & Reported model\\
\midrule
Full 60 &0&0&1.379 (fit)&1.379\\
First 30 &40.57\%&0&1.403&2.041\\
Last 30 &40.57\%&0&1.403&1.895\\
\bottomrule
\end{tabular}
\end{center}
\tabcap{6}{Input projections and illustrative gain ratios. The analytic readout uses a quadrature magnitude. The model ratios are included for context. The calculation does not test the empirical fit of this kernel.}

Smooth weighting alone can produce a full-window preference. This particular weighting predicts a smaller half-window ratio than either reported value. The comparison motivates matching window means and testing actual attention rows.
\newpage
\section{Prior claims and the scope of our contribution}
\lead{What has already been proposed.}
Hong \cite{hong} studied oscillatory structure in a character-level GPT using channel correlations and autocorrelations across generation snapshots, tokens and layers. Ruscio et al.~\cite{ruscio} analyzed attention spectra and wavelet-like organization across pretrained models and training checkpoints. Their reconstruction errors assess recovery of a transformed signal. Figure~1 instead measures recovery of a downstream task margin after a local score contribution has been replaced.

Maitra \cite[Secs.~2.7 and 4.2--4.3]{maitra} explicitly proposed sinusoidal probing and a frequency-division account of superposition. The proposed momentum augmentation applies a positional difference operator to queries and keys. The paper's small-signal analysis varies queries at fixed keys and values, while Appendix~P also reports spectra of attention weights. Our value intervention holds the receiving attention matrix fixed and tests how much the resulting value contribution changes final logits. These measurements distinguish the effect of a signal from the spectrum of the weights multiplying it.

\lead{Why the distinctions matter.}
A backward circular difference multiplies a mode by $1-e^{-2\pi i k/N}$. Except at DC, this changes amplitude and phase while preserving its frequency. For $q_t=\cos(2\pi k t/N)$ and $S$ a one-step cyclic delay, $\ip{q}{q-Sq}=\norm{q-Sq}^2/2$. For $N=120$ and $k=2$, the cosine between the two vectors is about 0.0523 despite identical spectral support. Near orthogonality alone cannot establish frequency-separated message channels. Similarly, a local linear map need not preserve frequency unless additional structure holds, as Eq.~\eqref{eq:transport} illustrates.

\lead{The closest experimental controls.}
Barbero et al.~\cite[App.~E.1]{barbero} report nearly constant query and key structure by token class within a rotary plane. Zhang et al.~\cite[Sec.~3.3 and App.~C.5]{tables} analyze column-averaged queries and keys with column-index rotations and intervene on table delimiters. Our narrower test uses token distances and four supplied roles to replace one native score contribution on new layouts while the absolute-slot control fails to transfer equally well. The comparison does not establish that the model internally represents our supplied categories.

FAEDKV \cite[Sec.~3.2]{faed} already measures perplexity changes after frequency bands are removed from key and value caches. A public GPT-2 pilot \cite{noel} transfers residual differences projected onto graph-frequency bands and finds a strong last-position baseline. We do not claim priority for frequency ablations or spectral patching. The component-subtraction and magnitude-matching experiments in Section~\ref{sec:value} ask where a particular output sensitivity arises. Together with the phase-transfer and mixing experiments they test a common description across sites. The results do not demonstrate that one fact traverses all three sites.
\newpage
\section{What the evidence establishes}
\lead{Three predictions at distinct sites.}
A template indexed by token roles recovers a local pairing-margin effect after row spacing changes. Phase and product rules predict responses to unseen displacements and injected tones. A frequency-dependent value contribution reaches the output when we hold the receiving head's attention weights fixed. These tests were performed at different sites. They do not trace one encoded fact from layer 2 to layer 9.

\lead{Separating frequency from smoothness.}
The window calculation in Section~\ref{sec:window} shows how smooth weighting can favor low frequencies. A direct test would decompose a unit edit on the active positions into a constant unit vector $u$ and a centered unit residual $r$,
\[
 x=a u+\sqrt{1-a^2}\,r.
\]
Testing $u$ and $r$ separately and varying the residual sign at fixed mean and energy would isolate sensitivity to the constant component. Since demeaning changes the spectrum, comparisons should include complete cycles over longer windows and nonperiodic signals matched in roughness.

\lead{Testing independent information channels.}
Consider a passage giving a destination and a date. A selective channel should allow an intervention to disrupt one answer while sparing the other. We propose selecting sites, windows, bands and directions on a discovery set, then freezing them for new passages. Both questions would share the same prefix. Interventions would remove naturally occurring components before the question appears.

Let $D_{ij}$ denote the drop in the log probability margin of the correct answer over a foil for question $j$ after deleting band $i$. With matched answer lengths, the hypothesis predicts
\[
  D_{AA}-D_{BA}>0,\qquad D_{BB}-D_{AB}>0 .
\]
Both contrasts should survive changes in fact order and distance from the query. Controls would exclude DC and match neighboring-band edits in energy, location and direction. The test should also require small off-target losses, independent reconstruction and selective transfer from minimally edited donors compared with unrelated donors. Resampling whole passages would preserve the pairing.

\section{Conclusion}
The evidence for wave processing in Qwen3-0.6B-Base rests on three results. A waveform can replace a task-relevant score component, phase and multiplication rules predict internal changes, and an isolated value contribution affects the output differently across frequencies. Matching intervention magnitudes nearly eliminates the measured advantage between heads, limiting the evidence for additional downstream selectivity. Cross-model replication is underway. Whether distinct frequency bands carry independently readable facts remains open.
\newpage

\section*{Author contribution, methods and disclosure}
\lead{Author contribution.}
Zhenyu Feng proposed testing whether a wave model can predict how a pretrained Transformer processes information. Drawing on an analogy with communication systems, Feng also asked whether different messages could share a channel and remain separately readable. The latter question remains open.

\lead{Methodological context.}
The analysis builds on attention \cite{attn}, rotary position encoding \cite{rope,fope} and token-axis spectral probes \cite{prism,probe}. Related work studies learned signal-processing modules \cite{verma}, phase interventions in complex-valued networks \cite{wave}, and Fourier modes over arithmetic values \cite{nanda}. Intervention and metric choices affect localization \cite{patch}.

\lead{Data and verification.}
We report aggregate results from the Qwen3 experiments. We checked the arithmetic in Section~\ref{sec:cross} and the analytic controls in Section~\ref{sec:window} using the values and assumptions stated there. We did not independently reanalyze individual outputs, assess sample overlap across rounds or reproduce the original resampling procedure when preparing this manuscript. Aggregate means alone cannot establish uncertainty in paired comparisons.

\lead{Use of AI tools.}
The author used OpenAI's ChatGPT and Codex extensively to develop experimental controls, write code, analyze results, search the literature, prepare figures, check mathematical calculations and draft the manuscript. The author takes responsibility for the content of this paper, including its interpretations and conclusions.


\begingroup\footnotesize
\begin{thebibliography}{19}
\setlength{\itemsep}{0.6pt}\setlength{\parskip}{0pt}
\bibitem{rope} J. Su et al. RoFormer: Enhanced Transformer with Rotary Position Embedding. 2021. \arx{2104.09864}.
\bibitem{qwen} A. Yang et al. Qwen3 Technical Report. 2025. \arx{2505.09388}.
\bibitem{model} Qwen Team. \href{https://huggingface.co/Qwen/Qwen3-0.6B-Base}{Qwen3-0.6B-Base, model card}. Hugging Face, 2025.
\bibitem{glu} N. Shazeer. GLU Variants Improve Transformer. 2020. \arx{2002.05202}.
\bibitem{attn} A. Vaswani et al. Attention Is All You Need. \emph{NeurIPS}, 2017. \arx{1706.03762}.
\bibitem{barbero} F. Barbero et al. Round and Round We Go! What makes Rotary Positional Encodings useful? 2024. \arx{2410.06205}.
\bibitem{fope} E. Hua et al. \href{https://proceedings.mlr.press/v267/hua25b.html}{Fourier Position Embedding: Enhancing Attention's Periodic Extension for Length Generalization}. \emph{ICML}, 2025.
\bibitem{prism} A. Tamkin, D. Jurafsky, and N. Goodman. Language Through a Prism: A Spectral Approach for Multiscale Language Representations. \emph{NeurIPS}, 2020. \arx{2011.04823}.
\bibitem{probe} M. M\"uller-Eberstein, R. van der Goot, and B. Plank. \href{https://aclanthology.org/2022.emnlp-main.527/}{Spectral Probing}. \emph{EMNLP}, 7730--7741, 2022.
\bibitem{verma} P. Verma and M. Pilanci. Towards Signal Processing in Large Language Models. 2024. \arx{2406.10254}.
\bibitem{wave} A. Yildirim and \.I. Y\"uceda\u{g}. \href{https://proceedings.mlr.press/v306/yildirim26a.html}{Language as a Wave Phenomenon: Semantic Phase Locking and Interference in Neural Networks}. \emph{ICML}, 2026.
\bibitem{nanda} N. Nanda et al. Progress measures for grokking via mechanistic interpretability. 2023. \arx{2301.05217}.
\bibitem{patch} F. Zhang and N. Nanda. Towards Best Practices of Activation Patching in Language Models: Metrics and Methods. 2023. \arx{2309.16042}.
\bibitem{hong} T. Hong. Coherent Wave Dynamics and Language Generation of a Generative Pre-trained Transformer. 2023. \arx{2305.05061}.
\bibitem{ruscio} V. Ruscio, U. Nanni, and F. Silvestri. \href{https://aclanthology.org/2025.acl-long.303/}{Beyond Position: The Emergence of Wavelet-like Properties in Transformers}. \emph{ACL}, 6074--6088, 2025.
\bibitem{maitra} K. Maitra. Momentum Attention: The Physics of In-Context Learning and Spectral Forensics for Mechanistic Interpretability. 2026. \arx{2602.04902v2}.
\bibitem{tables} X. Zhang et al. How Do Language Models Understand Tables? A Mechanistic Analysis of Cell Location. 2026. \arx{2602.08548}.
\bibitem{faed} R. Li et al. \href{https://aclanthology.org/2025.findings-emnlp.914/}{FAEDKV: Infinite-Window Fourier Transform for Unbiased KV Cache Compression}. \emph{Findings of EMNLP}, 16856--16866, 2025.
\bibitem{noel} V. No\"el. \href{https://vcnoel.github.io/spectral-trust/use-cases/frequency-patching/}{Frequency-resolved patching}. Spectral-trust software documentation, pilot experiment. Accessed 15 December 2026.
\end{thebibliography}
\endgroup
\end{document}